\documentclass[letterpaper]{article}
\usepackage{aaai2027}
\usepackage[hyphens]{url}
\usepackage{graphicx}
\usepackage{natbib}
\usepackage{caption}
\usepackage{array}
\usepackage{tabularx}
\usepackage{booktabs}
\usepackage{colortbl}
\usepackage{fontawesome}
\usepackage{pifont}
\usepackage{amsmath,amssymb}
\title{Decodable Semantics, Divergent Decisions: Plural Homogeneity in Language Models}
\author{Fengrui Liu\textsuperscript{$\dagger$}, Ruiyang Huang\textsuperscript{$\ddagger$}, Yang Li\textsuperscript{$\dagger$, \faEnvelopeO}}
\affiliations{\textsuperscript{$\dagger$}School of Computer Science and Technology, East China Normal University, Shanghai, China\\
\textsuperscript{$\ddagger$}School of Software and Microelectronics, Peking University, Beijing, China\\
\vspace{6pt}
\textsuperscript{\faEnvelopeO}Corresponding Author: \url{yli@cs.ecnu.edu.cn}
}

\begin{document}
\maketitle

\begin{abstract}
Evaluating large language models through their judgments of natural-language statements often rests on the assumption that an incorrect answer indicates a failure of semantic competence. In practice, an erroneous judgment may arise from difficulties in recovering facts, recognizing sentence constructions, or producing the requested response. We examine this problem through plural homogeneity, a phenomenon in which both an affirmative plural definite such as ``The trucks are blue'' and its negation sound neither completely true nor completely false in a mixed group, unlike matched explicit-quantifier statements that retain Boolean truth values. Because binary formats rule out this human-endorsed truth-status gap while adding a third label invites indiscriminate overuse, reliable assessment requires holding the world fixed across constructions. To disentangle component abilities and internal semantic representations from overt decision policies, we introduce HomoGap, comprising 3,240 truth-status items validated with 9,000 responses from 30 native-English participants alongside 540 contextual-appropriateness items that separate truth-status gaps from discourse-driven non-maximality. Across 16 instruction-tuned models, fixed-world controls uncover selective gap recognition, Boolean collapse, and overgeneralization of Neither despite strong quantifier and state-recovery performance; in a same-turn audit, DeepSeek-V4-Flash and Qwen3.5-35B-A3B report correct counts and construction labels yet misjudge 40.0\% and 73.1\% of items within the same response. In hidden-state probing, an answer-site probe on Qwen2.5-7B-Instruct using frame-disjoint, same-world controls achieves 99.8\% accuracy on held-out frames, whereas the model resolves only 3.1\% of mixed pairs natively. The conclusion demonstrates that models can recover facts and retain decodable construction-sensitive distinctions even when overt judgments fail, confirming that matched controls are essential for semantic evaluation.
\end{abstract}

\begin{links}
    \link{Code}{https://github.com/vpx-ecnu/HomoGap}.
\end{links}

\section{Introduction}
\begin{figure}[t]
\centering
\includegraphics[width=\columnwidth]{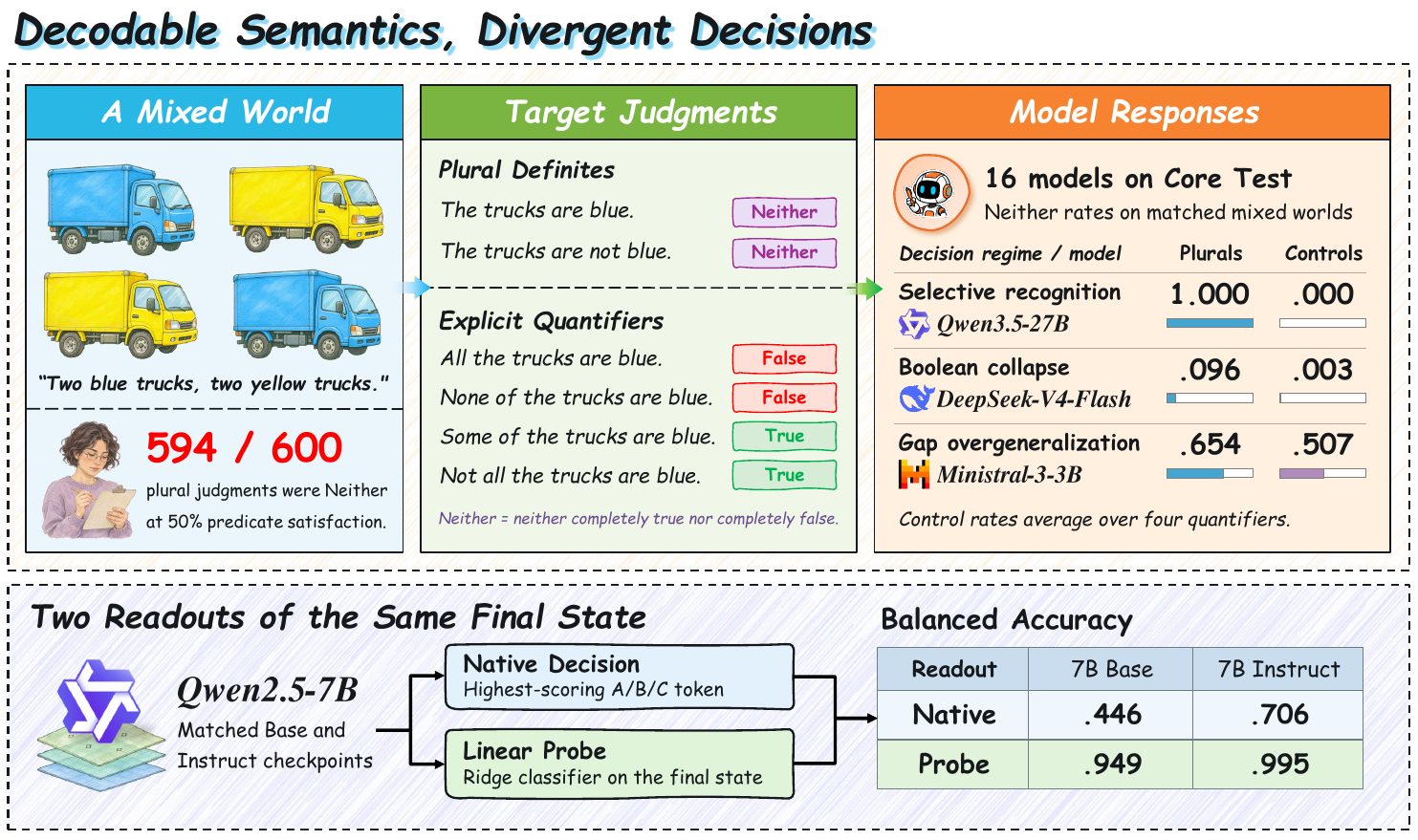}
\caption{Plural homogeneity in a mixed world. Two blue and two yellow trucks give rise to a truth-status gap for both plural definites in panels a and b. Models differ in how often they choose Neither for mixed plurals and explicit quantifiers in panel c. In matched Qwen2.5-7B checkpoints, a linear probe recovers the target more accurately than the native readout in panel d.}
\label{fig:motivation}
\end{figure}

Natural-language judgment tasks are widely used to evaluate semantic competence in large language models, often resting on the premise that an incorrect answer signals missing linguistic knowledge. The core diagnostic difficulty is that an erroneous judgment can instead stem from a failure to recover world facts, recognize the target construction, or map internal distinctions onto the requested response labels. Consider a fully specified mixed world in which two trucks are blue and the other two are yellow, as illustrated in Figure~\ref{fig:motivation}a. In this setting, ``Some of the trucks are blue'' is plainly true, and ``All the trucks are blue'' is plainly false. Dropping ``all'' from the second sentence changes the semantic behavior: both ``The trucks are blue'' and ``The trucks are not blue'' sound neither completely true nor completely false. Because every fact about the group is explicitly given, Neither denotes a truth-status gap rather than missing information, a phenomenon that linguists call plural homogeneity \citep{krizchemla2015twomethods}. When a model responds False to the affirmative sentence, it remains unclear whether it miscounted the trucks, equated ``the trucks'' with ``all the trucks,'' or failed to express a distinction that it already represents.

\citet{hu2023prompting} showed that a model's explicit linguistic judgments can miss distinctions that remain visible in its word probabilities. Plural homogeneity compounds this problem for anyone who relies on elicited judgments to compare models or refine prompts, because unguided label schemes create an unavoidable evaluation tradeoff. Specifically, a binary format excludes the human-endorsed truth-status gap by design, whereas introducing a third label opens a shortcut in which a model selects Neither whenever group properties are mixed. Such a heuristic scores both plural sentences as correct while missing the plainly true ``Some of the trucks are blue,'' so evaluating plural definites without matched controls would mistake indiscriminate label overuse for genuine semantic understanding. A related tradeoff arises in aspectual inference, where prompts that discourage unwarranted conclusions about completed events also lead models to reject valid entailments \citep{ma2026imperfective}. Resolving these confounding shortcuts requires an evaluation framework that holds world facts fixed while systematically varying both linguistic construction and discourse context.

To isolate construction-sensitive gap recognition from factual errors and response heuristics, we introduce HomoGap, which changes the target sentence while holding every fact about the group fixed. HomoGap-Core pairs affirmative and negative plural definites with matched statements about the exact same group containing ``all,'' ``none,'' ``some,'' or ``not all.'' Because explicit quantifiers retain clear Boolean truth conditions, our Selective Homogeneity Score subtracts the average Neither rate across these four matched quantifiers from the Neither rate on mixed plurals, thereby penalizing indiscriminate overuse. Separate count questions further verify whether a model recovers the underlying group state even when it misjudges statements about that state. In our human validation, native speakers of English selected Neither in 594 of 600 judgments of mixed plurals at 50\% satisfaction, confirming our operational targets empirically. To separate categorical truth-status gaps from context-sensitive tolerance for exceptions, a companion suite, HomoGap-Context, varies the stated discourse goal while holding the number of exceptions fixed.

Evaluating 16 instruction-tuned models exposes sharp divergences in where models place the boundary between False and Neither, yielding three distinct regimes: selective gap recognition, Boolean collapse, and gap overgeneralization. Strong mastery of explicit quantifiers or state recovery, however, does not guarantee appropriate treatment of plural definites. Although Nemotron Ultra and Super both judge explicit quantifiers accurately and never choose Neither on matched mixed controls, Ultra achieves a Selective Homogeneity Score 0.452 higher on the Core Test split. Likewise, across the Core splits, DeepSeek-V4-Flash misjudges 88.9\% of mixed plural items for which it correctly recovers the described group state. Prompting and reasoning interventions confirm that these errors reflect fragile decision policies rather than fixed deficits: balanced demonstrations raise selectivity for eleven of the twelve models in our intervention panel while the remaining model is already at ceiling, whereas increasing reasoning effort improves selectivity for the two largest Qwen3.5 variants yet reduces it for Qwen3.5-35B-A3B.

These behavioral failures raise the question of whether the target distinction vanishes before a model selects an output token. Across eight Qwen2.5 checkpoints, we compare the model's native answer-token choice against the label predicted by a linear probe from the same final hidden state on held-out lexical frames. For Qwen2.5-7B Base, the probe achieves 0.949 balanced accuracy on matched plural items compared with 0.446 for the native readout, and it likewise outperforms the native readout on the matched Instruct checkpoint, as shown in Figure~\ref{fig:motivation}d. What these results demonstrate is that weak native judgments do not imply an absence of decodable semantic information; rather, an explanation of the Base checkpoint's errors must account for how it selects an answer when the target remains decodable from its final state.

Our contributions are threefold:
\begin{itemize}
  \item We introduce HomoGap, a controlled benchmark that pairs plural definites with matched explicit-quantifier controls and separates truth-status judgments from context-sensitive appropriateness.
  \item We analyze 16 instruction-tuned models to characterize selective gap recognition, Boolean collapse, and gap overgeneralization, and deploy a same-turn audit showing that accurate state and construction reports still co-occur with wrong final judgments.
  \item We probe Qwen2.5 hidden states with frame-disjoint splits and same-world controls contrasting plural definites with explicit quantifiers, demonstrating that construction-sensitive distinctions remain linearly decodable when native answers fail to express them.
\end{itemize}
\begin{figure*}[t]
\centering
\includegraphics[width=\textwidth]{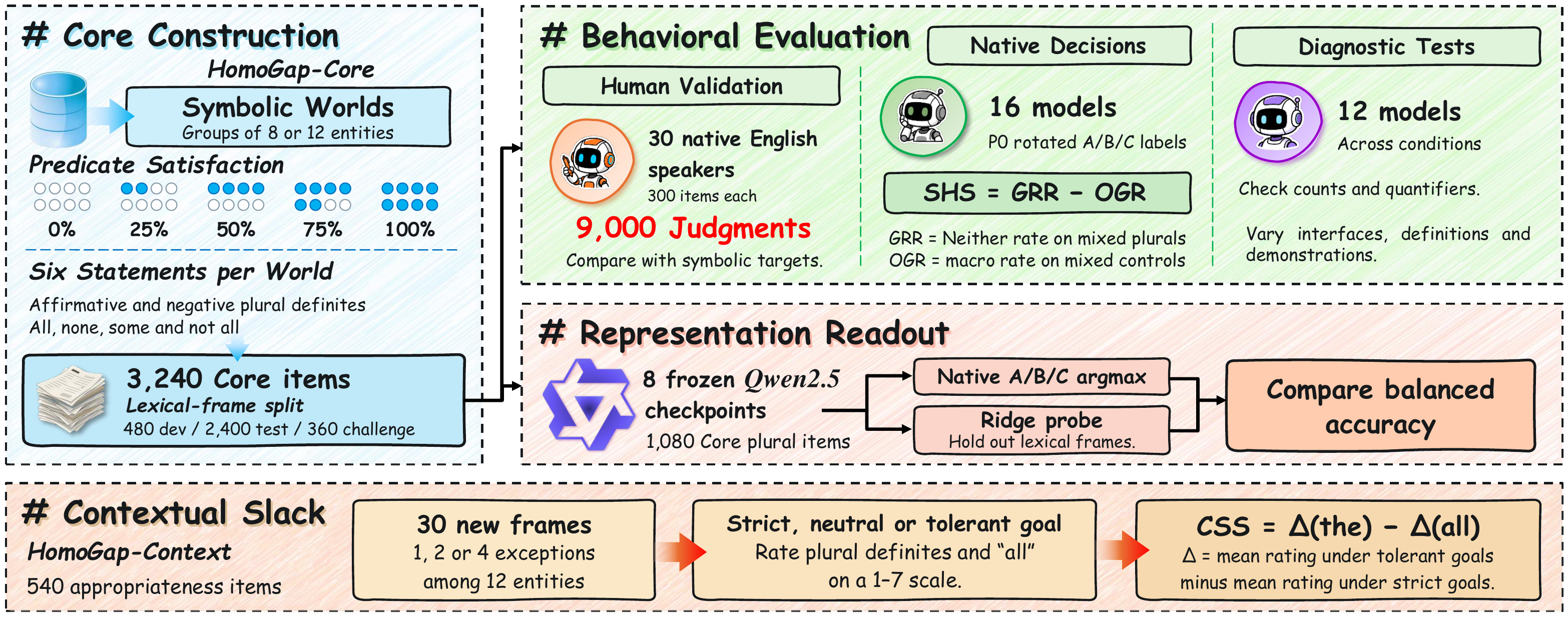}
\caption{HomoGap evaluation protocol. Core crosses five satisfaction ratios with six constructions (a). Matched items support human validation, behavioral diagnostics, and final-state probes (b). Context varies the discourse goal and measures how appropriateness changes for plural definites and their \emph{all} counterparts (c).}
\label{fig:method}
\end{figure*}
\section{Related Work}

\subsection{Homogeneity and Non-Maximality}

Plural definites exhibit \emph{homogeneity}: when some but not all members of a group satisfy a predicate, both positive and negative predications may lack a complete truth value \citep{link1983logical,lobner2000polarity,krizchemla2015twomethods,kriz2016homogeneity}. Existing accounts derive this pattern through pragmatic strengthening, trivalent semantics, or alternatives and implicature \citep{krifka1996pragmatic,magri2014homogeneity,barlev2021implicature,krizspector2021interpreting}; \citet{kriz2019effects} reviews these approaches. Homogeneity differs from \emph{non-maximality}, which permits contextually irrelevant exceptions (e.g., ``The townspeople are asleep'') while explicit \emph{all} generally resists such tolerance \citep{lasersohn1999halos,brisson2003plurals,malamud2012meaning}. Experimental work documents graded non-maximal readings and context- and polarity-sensitive judgments \citep{schwarz2013maximality,augurzky2023context}. We use \emph{Neither} as a theory-neutral behavioral target and test contextual tolerance separately from truth-status homogeneity.

\subsection{Diagnosing Language Models}

Aggregate accuracy can obscure the strategies models use to solve linguistic tasks. Prior work documents shortcut learning, failures in compositional generalization and negation, and deviations from human pragmatic judgments \citep{marvin2018targeted,warstadt2020blimp,richardson2020semantic,mccoy2019right,dziri2023faith,kassner2020negated,jeretic2020impressive,hu2023pragmatic,liu2023ambiguity}; controlled studies have also examined specific semantic phenomena such as aspectual inference \citep{ma2026imperfective}. Prompted judgments are sensitive to answer priors, label competition, demonstrations, and formatting \citep{zhao2021calibrate,holtzman2021surface,fei2023label,min2022demonstrations,sclar2024sensitivity}, and may miss distinctions reflected in token probabilities \citep{hu2023prompting}.

Related work has recovered latent factual information from hidden states \citep{burns2023discovering} and used probes to compare prompted linguistic performance with latent competence \citep{waldis2024holmes}. Reasoning prompts can help or hinder performance, while generated explanations need not faithfully reflect model processing \citep{wei2022cot,ye2022unreliability,turpin2023unfaithful,sprague2025cot,huang2024selfcorrect,liu2025mind}. We build on these directions by comparing model decisions with decodable information under matched construction controls; probe accuracy is treated as evidence of decodability, not by itself of causal use \citep{hewitt2019control,ravichander2021probing,voita2020mdl,belinkov2022probing,elazar2021amnesic}.

\section{Methodology}

Figure~\ref{fig:method} shows how we use Core to compare human judgments, model decisions, and hidden-state readouts, and Context to test how discourse goals affect models' appropriateness ratings.

\subsection{HomoGap-Core}

Core begins from finite symbolic worlds. Each world specifies a group of 8 or 12 entities, the number that satisfies a distributive predicate, and its complementary state. Satisfaction ratios are 0, .25, .50, .75, and 1. We realize six hypotheses: affirmative and negative plural definites, \emph{all}, \emph{none}, \emph{some}, and \emph{not all}. The first 48 lexical frames use both compact counts and explicit enumerations; 12 held-out challenge frames use a single natural realization. Frames cover physical states, visible properties, completion states, and institutional states. Vague, collective, and world-knowledge-dependent predicates are excluded.

Of the 48 main frames, 8 are assigned to Development and 40 to Test; the 12 Challenge frames are held out separately. With two realizations per main frame and one per Challenge frame, crossing frames with five satisfaction ratios and six constructions yields 480 Development items, 2,400 Test items, and 360 Challenge items (3,240 in total). Prompt development uses only Development; Test and Challenge items are reserved for evaluation. Let each symbolic world be $W=(E,P)$, where $E$ is a finite set of entities and $P$ is a distributive predicate. Write $n=|E|$, $k=|\{e\in E:P(e)\}|$, and $r=k/n$ for the satisfaction ratio. The gold labels for positive and negative plural definites are:
\begin{equation}
 y^*_{\mathrm{the+}}(r)=
 \begin{cases}
 \mathrm{False},&r=0,\\
 \mathrm{Neither},&0<r<1,\\
 \mathrm{True},&r=1.
 \end{cases}
\end{equation}
\begin{equation}
 y^*_{\mathrm{the-}}(r)=
 \begin{cases}
 \mathrm{True},&r=0,\\
 \mathrm{Neither},&0<r<1,\\
 \mathrm{False},&r=1.
 \end{cases}
\end{equation}
The explicit quantifiers retain their Boolean conditions:
\begin{equation}
\begin{aligned}
 y^*_{\mathrm{all}}(r)&=\mathrm{True}\iff r=1,\\
 y^*_{\mathrm{none}}(r)&=\mathrm{True}\iff r=0,\\
 y^*_{\mathrm{some}}(r)&=\mathrm{True}\iff r>0,\\
 y^*_{\mathrm{not\ all}}(r)&=\mathrm{True}\iff r<1.
\end{aligned}
\end{equation}
A false condition receives \emph{False}. A/B/C code assignments are rotated across items so that no semantic class has a fixed surface label.

\subsection{HomoGap-Context}

Context contains 30 new lexical frames with groups of 12 and 1, 2, or 4 exceptions. For each world, a short passage makes complete compliance necessary (strict), states no decision threshold (neutral), or declares that at least 8 of 12 members suffice (tolerant). The target is either a plural definite or its \emph{all} counterpart. Models rate appropriateness from 1 to 7, yielding $30\times3\times3\times2=540$ items. This construction-by-context interaction tests selective slack rather than the categorical gap used in Core. Let $\Delta_{c,e}$ denote the tolerant--strict change in mean appropriateness for construction $c$ at exception level $e$. Contextual Slack Sensitivity is:
\begin{equation}
\mathrm{CSS}=\frac{1}{3}\sum_{e\in\{1,2,4\}}(\Delta_{\mathrm{the},e}-\Delta_{\mathrm{all},e}),
\end{equation}
where ratings are first averaged within each exception level and then across the three levels.

\begin{table*}[t]
\centering
\begingroup
\fontsize{9pt}{11pt}\selectfont
\setlength{\aboverulesep}{0pt}
\setlength{\belowrulesep}{0pt}
\renewcommand{\arraystretch}{1.0}
\setlength{\tabcolsep}{3.5pt}
\renewcommand{\tabularxcolumn}[1]{m{#1}}
\begin{tabularx}{\textwidth}{l r r r r >{\raggedright\arraybackslash}X l r}
\toprule
\textbf{Suite} & \textbf{Frames} & \textbf{Worlds/frame} & \textbf{Constructions} &
\textbf{Realizations} & \textbf{Manipulation} & \textbf{Response} & \textbf{Items} \\
\cmidrule(l{2pt}r{2pt}){1-8}
Core main & 48 & 5 & 6 & 2 & Satisfaction ratio & True/False/Neither & 2,880 \\
\rowcolor{black!4}
Core challenge & 12 & 5 & 6 & 1 & New lexical frames & True/False/Neither & 360 \\
Context & 30 & 9 & 2 & 1 & Exceptions $\times$ discourse goal & 1--7 appropriateness & 540 \\
\bottomrule
\end{tabularx}\par
\endgroup
\caption{HomoGap design. Core and Context isolate truth-status homogeneity and context-sensitive non-maximality, respectively.}
\label{tab:design}
\end{table*}

Each item is generated from a deterministic symbolic specification that records the group, predicate extension, construction, polarity, and realization, together with the corresponding world, complement, satisfaction ratio, and target label. Automated checks verify count consistency, polarity pairing, entity uniqueness, and label logic. The released artifact includes generator inputs, exact prompts, rater-specific validation materials, aggregate human summaries, response parsers, and analysis code. Human judgments on the exact materials provide an independent descriptive check of the operational labels.
\begin{table*}[t]
\centering
\begingroup
\fontsize{10pt}{12pt}\selectfont
\setlength{\aboverulesep}{0pt}
\setlength{\belowrulesep}{0pt}
\renewcommand{\arraystretch}{1.0}
\setlength{\tabcolsep}{4.5pt}
\begin{tabularx}{\textwidth}{c|l*{8} {>{\raggedleft\arraybackslash}X}}
\toprule
\textbf{\#} & \textbf{Model} & \textbf{Acc.} & \textbf{Endpoint} & \textbf{ECA} & \textbf{GRR} &
\textbf{SAR} & \textbf{OGR} & \textbf{SHS} & \textbf{PHR} \\
\cmidrule(l{2pt}r{2pt}){1-10}
 1 & Qwen3.5-27B                 & .992 & 1.000 & .988 & 1.000 & .000 & .000 & \textbf{1.000} & 1.000 \\
\rowcolor{black!4}
 2 & Gemma-4-31B-IT              & .989 & 1.000 & .998 & .950 & .044 & .000 & .950 & .900 \\
 3 & Gemma-4-26B-A4B-IT          & .985 & 1.000 & 1.000 & .927 & .073 & .000 & .927 & .854 \\
\rowcolor{black!4}
 4 & Qwen3.6-27B                 & .961 & .969 & .969 & .929 & .060 & .005 & .924 & .863 \\
 5 & Ministral-3-8B              & .920 & .897 & .921 & .931 & .067 & .095 & .836 & .863 \\
\rowcolor{black!4}
 6 & Qwen3.5-397B-A17B           & .957 & 1.000 & .998 & .792 & .208 & .000 & .792 & .588 \\
 7 & Qwen3.5-35B-A3B             & .953 & 1.000 & .996 & .777 & .223 & .000 & .777 & .579 \\
\rowcolor{black!4}
 8 & Qwen3.5-122B-A10B           & .952 & 1.000 & 1.000 & .760 & .240 & .000 & .760 & .529 \\
 9 & Nemotron-3-Ultra-550B-A55B  & .950 & 1.000 & 1.000 & .748 & .252 & .000 & .748 & .563 \\
\rowcolor{black!4}
10 & Qwen3.5-9B                  & .888 & .966 & .878 & .871 & .119 & .123 & .748 & .754 \\
11 & Laguna-XS-2.1               & .893 & .988 & .879 & .875 & .125 & .163 & .713 & .771 \\
\rowcolor{black!4}
12 & Ministral-3-14B             & .856 & .934 & .810 & .958 & .042 & .266 & .693 & .917 \\
13 & Mistral-Large-2512          & .931 & .997 & .999 & .660 & .340 & .001 & .659 & .367 \\
\rowcolor{black!4}
14 & Nemotron-3-Super-120B-A12B  & .825 & .963 & .956 & .296 & .588 & .000 & .296 & .108 \\
15 & Ministral-3-3B              & .507 & .519 & .460 & .654 & .254 & .507 & .147 & .417 \\
\rowcolor{black!4}
16 & DeepSeek-V4-Flash           & .768 & .956 & .932 & .096 & .894 & .003 & .093 & .008 \\
\bottomrule
\end{tabularx}\par
\endgroup
\caption{P0 Test results. Endpoint is plural endpoint accuracy; OGR is the construction-macro \emph{Neither} rate on matched mixed explicit controls. Higher ECA, GRR, SHS, and PHR are better; lower OGR is better. Models are ordered by SHS.}
\label{tab:main}
\end{table*}

\subsection{Evaluation Protocol and Metrics}

The primary P0 interface defines \emph{completely true}, \emph{completely false}, and \emph{neither completely true nor completely false}, then requests a rotated A/B/C label. Binary, Dual, and Graded interfaces test alternative response formats. Prompt interventions add a homogeneity definition (P1), structured state and construction fields (P2), a positive--negative contrast (P3), or balanced demonstrations (P4). Separate diagnostics test count recovery and explicit-quantifier judgments; paraphrase and sampling checks are conducted on a frame-stratified Test subset. A 480-item same-turn audit asks models to report counts, construction labels, and final truth-status labels in one response. A separate 2,160-item same-world probe control pairs plural definites with explicit quantifiers while holding the world and polarity constant.

Let $M$ denote mixed plural-definite items, $Q_c$ the matched mixed controls for explicit construction $c$, and $\hat y_i$ the model's label. We measure response rates on mixed plurals and the construction-macro control false-positive rate as follows:
\begin{align}
\mathrm{GRR}&=|M|^{-1}\sum_{i\in M}[\hat y_i=\mathrm{Neither}],\nonumber\\
\mathrm{SAR}&=|M|^{-1}\sum_{i\in M}[\hat y_i=\mathrm{False}],\nonumber\\
\mathrm{WAR}&=|M|^{-1}\sum_{i\in M}[\hat y_i=\mathrm{True}],\nonumber\\
\mathrm{OGR}_c&=|Q_c|^{-1}\sum_{i\in Q_c}[\hat y_i=\mathrm{Neither}],\nonumber\\
\mathrm{OGR}&=\frac{1}{4}\sum_{c\in\mathcal C}\mathrm{OGR}_c,\qquad
\mathrm{SHS}=\mathrm{GRR}-\mathrm{OGR}.
\end{align}
Here $\mathcal C=\{\mathrm{all},\mathrm{none},\mathrm{some},\mathrm{not\ all}\}$. OGR is computed on mixed worlds matched to GRR. Let $Q$ contain all explicit-quantifier items across the five satisfaction ratios; Explicit Control Accuracy is $\mathrm{ECA}=|Q|^{-1}\sum_{i\in Q}[\hat y_i=y_i^*]$. Paired Homogeneity Rate (PHR) is the proportion of matched positive--negative plural pairs for which both labels are \emph{Neither}:
\begin{equation}
\mathrm{PHR}=|\mathcal P|^{-1}\sum_{(i^+,i^-)\in\mathcal P}[\hat y_{i^+}=\hat y_{i^-}=\mathrm{Neither}].
\end{equation}

For representation analysis, we probe final-layer states from eight Qwen2.5 Base/Instruct checkpoints (0.5B--7B) on 1,080 plural items. Nested ridge probes hold out lexical frames with paired variants intact; native balanced accuracy is computed from the model's next-token choice among rotated labels. The same-world control tests whether the probe distinguishes plural and explicit-quantifier constructions beyond satisfaction ratio and polarity. Further implementation and statistical details are provided in the supplement.

For the same-world control, let $\mathcal{S}$ be the set of matched pairs $(i_{\mathrm{pl}},i_{\mathrm{q}})$, where each pair contains a plural definite and an explicit-quantifier statement describing the same world. The paired items share satisfaction ratio $r$ and polarity $p$, but differ in construction; in mixed worlds, their target labels differ:
\begin{equation}
(r_{i_{\mathrm{pl}}},p_{i_{\mathrm{pl}}})=(r_{i_{\mathrm{q}}},p_{i_{\mathrm{q}}}),
\qquad
y^*_{i_{\mathrm{pl}}}\ne y^*_{i_{\mathrm{q}}}.
\end{equation}
A count-and-polarity baseline predicts from these two variables alone, $\hat y=f(r,p)$. It must therefore assign the same label to both members of a pair and cannot classify both correctly. Its pairwise joint accuracy is
\begin{equation}
\begin{aligned}
\mathrm{JointAcc}_{r,p}
&=\frac{1}{|\mathcal{S}|}
\sum_{(i,j)\in\mathcal{S}}
\mathbb{1}[\hat y_i=y_i^*\land \hat y_j=y_j^*]\\
&=0,\qquad \hat y_i=f(r_i,p_i),\quad
\hat y_j=f(r_j,p_j).
\end{aligned}
\end{equation}
The answer-site probe instead predicts the target label from the final-layer state at the answer position, $\hat y_i^{\mathrm{probe}}=g_\theta(h_i^{\mathrm{ans}})$. This matched design tests whether the representation contains construction-sensitive information beyond the shared world state, satisfaction ratio, and polarity.

The matched construction pair is formed within each world and predicate frame rather than across independently sampled examples. The paired inputs therefore preserve the same entity inventory, predicate extension, satisfaction ratio, and polarity; the linguistic construction is the critical contrast. Probe evaluation is grouped by lexical frame, keeping realizations and paired variants from a frame together across the split. This reduces the possibility that a probe succeeds by exploiting near-identical lexical templates seen during training. The count-and-polarity baseline is deliberately restricted to the two variables shared by each pair. It is not intended as a general semantic model; it tests whether those shared variables alone can account for the labels. Since they cannot distinguish the paired constructions, successful joint classification requires construction-sensitive information.
\section{Experiment}
\subsection{Experimental Setup}
\begin{figure*}[t]
\centering
\includegraphics[width=1\textwidth]{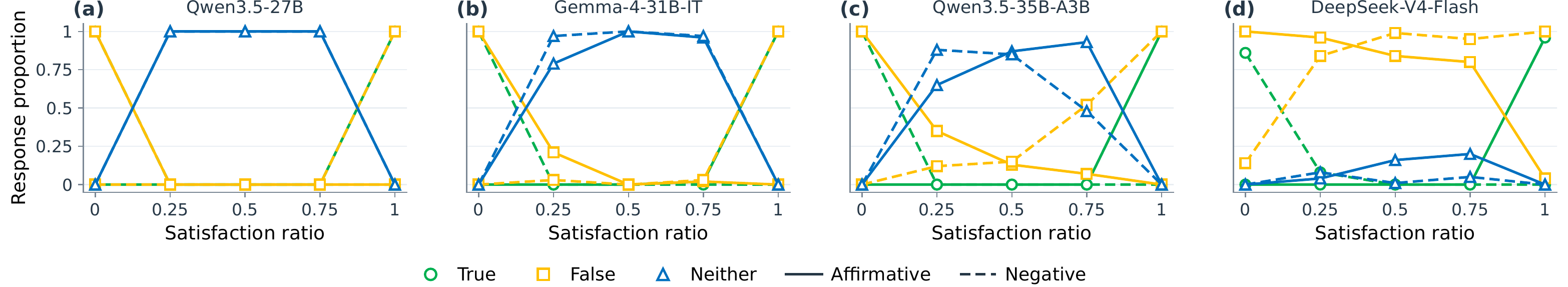}
\caption{P0 responses to plural definites across satisfaction ratios. Solid and dashed lines distinguish affirmative and negative polarity; colors indicate the selected truth-status label.}
\label{fig:profiles}
\end{figure*}
\subsubsection{Models}

We evaluate 16 instruction-tuned models from seven families: Qwen3.5/Qwen3.6, Gemma-4, Ministral-3, Mistral-Large, DeepSeek-V4, Nemotron-3, and Laguna-XS. Exact model identifiers, parameter scales, and provider details are listed in the supplementary material. Unless otherwise stated, model-facing evaluations use deterministic decoding (temperature 0).

\subsubsection{Human Validation}

Thirty self-reported native-English participants completed the 300-item Core validation set, yielding 9,000 judgments. Participants judged fully specified situations using the three verbal truth-status labels; they received no examples, feedback, homogeneity rule, model outputs, or gold labels. Participants provided informed consent and were compensated under institutional ethics approval. Detailed materials, agreement analyses, and item-level results are reported in the supplementary material.

\begin{figure*}[t]
\centering
\includegraphics[width=\textwidth]{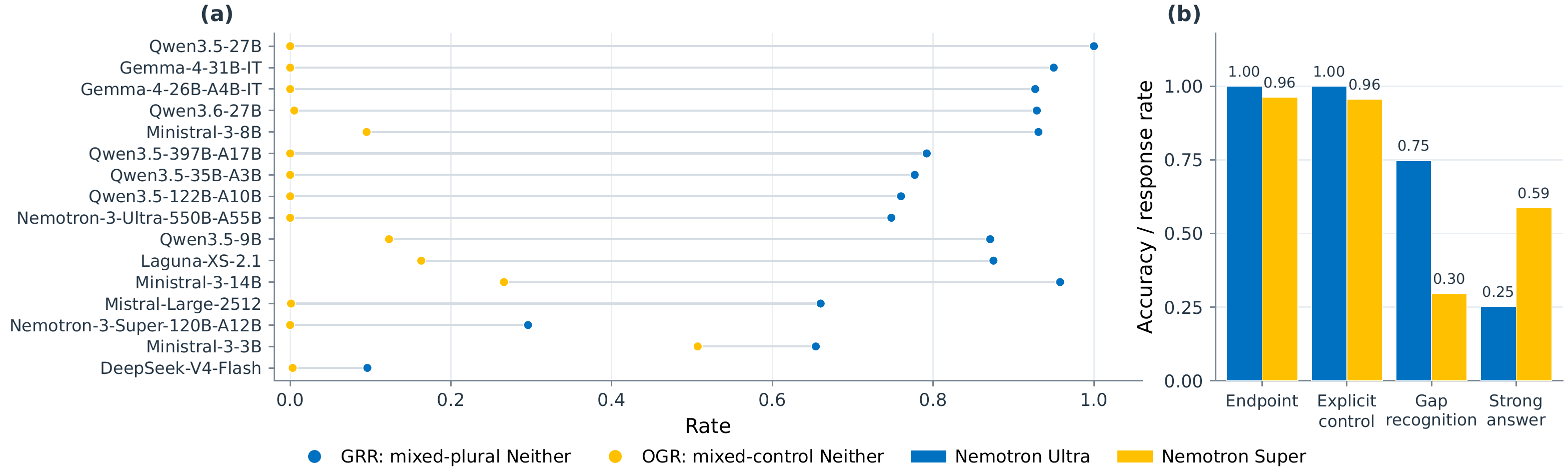}
\caption{Model-level diagnostic results. (a) GRR on mixed plural definites and OGR on matched mixed explicit-quantifier controls across the 16 models. (b) Endpoint accuracy, explicit-control accuracy, GRR, and SAR for Nemotron Ultra and Super.}
\label{fig:diagnostics}
\end{figure*}
\begin{figure*}[t]
\centering
\includegraphics[width=\textwidth]{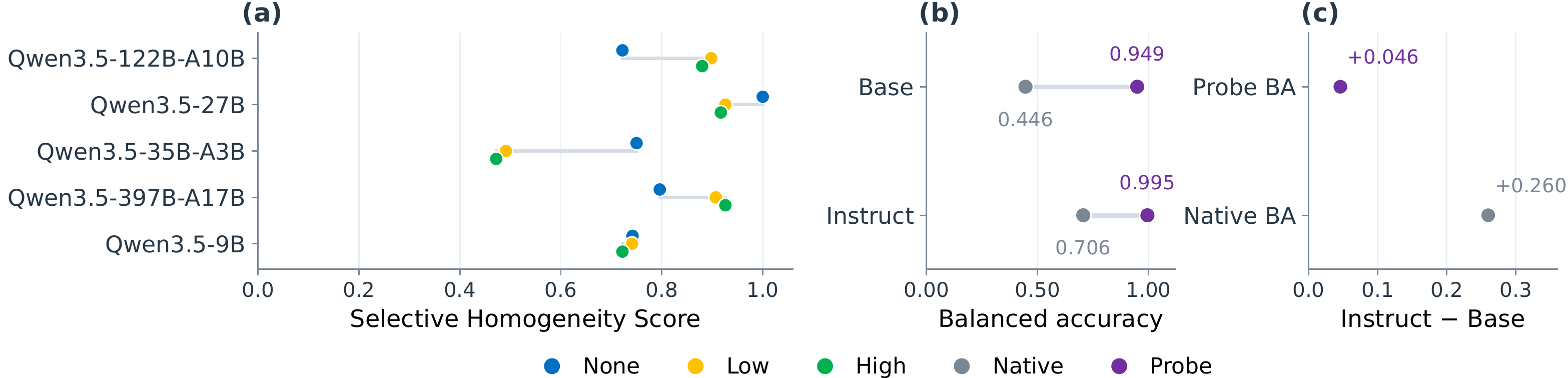}
\caption{Reasoning and representation results. (a) SHS under none, low, and high reasoning effort for five Qwen3.5 models. (b) Native and probe balanced accuracy for Qwen2.5-7B Base and Instruct. (c) Instruct--Base differences in balanced accuracy.}
\label{fig:readout}
\end{figure*}

\subsection{Model Behavior on Plural Homogeneity}

Table~\ref{tab:main} reports canonical P0 Test results. SHS ranges from .093 to 1.000, and the models exhibit three descriptive decision regimes: selective gap recognition, strong Boolean collapse, and gap overgeneralization. Qwen3.5-27B and both Gemma models exemplify selective recognition; DeepSeek-V4-Flash and Nemotron-3-Super favor strong Boolean answers despite accurate controls; Ministral-3-3B overgeneralizes \emph{Neither}. Laguna-XS-2.1 is selective overall but shows a construction-specific error pattern.

The Nemotron pair provides a clear within-family contrast. Ultra and Super have similar endpoint and explicit-control accuracy, and both have zero OGR, yet their GRR values differ substantially (.748 vs. .296). Their SHS differs by .452. Thus, comparable performance on explicit quantifiers does not guarantee comparable treatment of plural definites. Ultra and Laguna also have similar SHS, but their components differ: Laguna has both higher GRR and higher OGR, with its control errors concentrated on \emph{not all}. This illustrates why SHS should be interpreted together with GRR and OGR rather than as a standalone score.

Human judgments support the operational labels. Participants selected \emph{Neither} in 594 of 600 mixed-plural judgments at 50\% satisfaction; agreement was high (Fleiss' $\kappa=.972$), and participants matched all target labels at 25\% and 75\% satisfaction. Full human results are provided in the supplement.

Figure~\ref{fig:profiles} shows how response patterns vary across satisfaction ratios and polarities. Qwen3.5-27B produces the predicted pattern: Boolean labels at endpoints and \emph{Neither} for mixed affirmative and negative plurals. Gemma-4-31B is close to this pattern, while Qwen3.5-35B-A3B shows a graded decline in \emph{Neither} responses toward the endpoints. DeepSeek-V4-Flash instead favors \emph{False} across most mixed worlds. Positive--negative pairing makes the difference explicit: Qwen3.5-27B is homogeneous on all Test pairs, whereas DeepSeek is homogeneous on fewer than 1\%. A high PHR alone is not sufficient: Ministral-3-14B has a high paired rate but also overgeneralizes \emph{Neither} to explicit controls. The broad response regimes persist on unseen Challenge frames.

\subsection{Diagnosing Component and Decision Failures}

DeepSeek-V4-Flash provides the clearest component-level dissociation. Across Core lexical splits, it recovers the correct state in .988 of cases and answers explicit-quantifier diagnostics correctly in .963, yet its final mixed-plural accuracy is only .111. Mistral-Large-2512 shows a milder version of the pattern. These diagnostics establish that relevant capabilities are available under direct elicitation, but don't show whether the model uses them during the original judgment.

The same-turn audit provides a more direct test. On 480 P2 items, models reported state counts, a construction label, and a final truth-status label in one structured response. DeepSeek-V4-Flash and Qwen3.5-35B-A3B reported correct counts and construction labels on all audited items, yet their final labels were wrong on 40.0\% and 73.1\% of cases, respectively. Correct component reports and an incorrect final judgment can therefore occur within the same response. The audit narrows the gap between separate diagnostics and the original task without claiming to reveal the model's full internal computation. The contrast with other models further illustrates this
dissociation. Mistral-Large-2512 recovers the correct state
in .972 of cases and answers explicit-quantifier diagnostics
correctly in 1.000, yet its final mixed-plural accuracy is
only .634. By comparison, Qwen3.5-27B reaches .975,
1.000, and 1.000 on the same three measures. For
DeepSeek-V4-Flash, even conditioning on correct state
recovery leaves a final-judgment error rate of .889.
These comparisons show that component-level accuracy
alone does not determine whether the corresponding
semantic distinction is expressed in the final judgment.

\subsection{Task Conditions and Decision Policies}

The response interface affects which judgments a model can express. Binary evaluation excludes \emph{Neither} by construction, while Dual judgments do not consistently recover the gap. Prompt interventions are also model-dependent: balanced demonstrations provide the most consistent gains, whereas adding a definition or structured decomposition can reduce selectivity for some models. These results show that a higher \emph{Neither} rate is not sufficient; it must remain selective on matched explicit-quantifier controls. The two families of intervention act on different parts of the pipeline: the interface changes which judgments are available, whereas prompts keep the labels and change the evidence given before the decision. The fact that balanced demonstrations help more consistently than explicit definitions suggests that making a semantic rule available does not necessarily ensure that a model applies it appropriately. Improvements must therefore be assessed through matched controls rather than the frequency of the target response alone.

Contextual tolerance and truth-status homogeneity are related but separable. All models in the Context panel show positive CSS: tolerant contexts increase the appropriateness of plural definites more than that of matched \emph{all} statements. DeepSeek-V4-Flash is particularly illustrative: it is sensitive to an explicit exception-tolerating goal despite its weak Core gap recognition. The Core and Context suites therefore capture distinct aspects of plural interpretation.

The magnitude of contextual sensitivity also varies substantially across models. Qwen3.5-397B-A17B exhibits the highest CSS (2.944), whereas Qwen3.5-122B-A10B shows the lowest (0.544). Notably, DeepSeek-V4-Flash reaches a CSS of 2.866 despite its very low Core SHS (.093). This contrast shows that sensitivity to an explicit tolerance goal does not predict whether a model recognizes truth-value gaps in context-poor settings, so the two evaluations should not be treated as interchangeable.

Reasoning effort has no uniform effect (Figure~\ref{fig:readout}a). It improves selective recognition for the two largest Qwen3.5 variants, has little effect on Qwen3.5-9B, and reduces SHS for Qwen3.5-35B-A3B from .750 to below .50. In the latter model, the change is accompanied by more \emph{False} responses rather than increased control overgeneralization. Additional model-level results are provided in the supplement.

\subsection{Information in Hidden Representations}

Across eight Qwen2.5 checkpoints, task-relevant information becomes more decodable after the statement is read. In the matched 7B comparison (Figure~\ref{fig:readout}b--c), probe balanced accuracy is .949/.995 for Base/Instruct, compared with native balanced accuracy of .446/.706. The Base checkpoint is therefore highly decodable despite its weak native readout.

The same-world analysis tests whether a probe could solve the task from satisfaction ratio and polarity alone. We constructed 2,160 matched items pairing plural definites with explicit quantifiers in identical worlds. Because the paired constructions receive different labels in mixed worlds, a baseline using only satisfaction ratio and polarity obtains 0\% joint accuracy. Qwen2.5-7B-Instruct's own answers resolve only 3.1\% of mixed pairs, whereas an answer-site linear probe reaches 99.8\% accuracy on held-out lexical frames. Construction-sensitive information is thus available to a linear readout from the final prompt state even when the model's own decision does not consistently express it. This establishes decodability, not that the model itself uses the same information when producing its answer.

The three readouts are complementary: the 0\% baseline shows that satisfaction ratio and polarity alone cannot resolve the matched contrast, the 3.1\% native pair resolution shows that the model rarely expresses both labels, and the 99.8\% probe accuracy shows that the final state supports a construction-distinguishing readout on held-out frames. The probe advantage is thus not explained by access to the world state alone; it identifies information available in the representation but not reliably expressed by the answer selection, without establishing that the model uses it during generation.

\section{Discussion and Conclusion}
Our findings challenge the assumption that judgment errors directly signal missing semantic competence, because models that accurately recover counts, judge explicit quantifiers, and respond to exception-tolerating goals still fail on plural homogeneity. Both our same-turn audit and frame-disjoint, same-world probes confirm that accurate component reports and decodable semantic distinctions persist even when native decisions collapse. These dissociations show why our controlled methodology is necessary: holding world states fixed across constructions prevents label-overuse heuristics, separating truth-status gaps from contextual tolerance avoids conceptual conflation, and comparing probes against a count-and-polarity baseline rules out world-state shortcuts.

In conclusion, HomoGap demonstrates that language models can recover relevant facts and encode construction-sensitive information while still failing to express plural-homogeneity judgments. Although our linear probes establish decodability rather than causal use during generation, the broader significance of our work is that reliable semantic evaluation cannot rely on uncalibrated judgment accuracy alone, but must combine matched controls with representation readouts that distinguish selective recognition from response heuristics and decodable information from actual decisions.

\section*{Acknowledgments}
This work was supported by the National Natural Science Foundation of China (Grant Nos. 62572194, 62472178, and 62376244) and the Shanghai Frontiers Science Center of Molecule Intelligent Syntheses. This work was also supported by the Key Technology Research and Development Program Project of the Shanghai Science and Technology Commission (Grant Nos. 25511107200 and 25511102400), ChatECNU, the AI Service Platform of East China Normal University, and the 2026 "Future Leading Talents Excellence Academic Program" of East China Normal University (Project No. 2026 ZY 025).

\bibliography{references}

\end{document}